\documentclass[letterpaper]{article} %
\usepackage{aaai2027}  %
\usepackage[hyphens]{url}  %
\usepackage{graphicx} %
\usepackage{natbib}  %
\usepackage{caption} %
\usepackage{algorithm}
\usepackage[italicComments=false]{algpseudocodex}
\usepackage{newfloat}
\usepackage{listings}
\DeclareCaptionStyle{ruled}{labelfont=normalfont,labelsep=colon,strut=off} %
\floatstyle{ruled}
\newfloat{listing}{tb}{lst}{}
\floatname{listing}{Listing}

\usepackage{booktabs}

\title{Safety Verification of Additive Tree Ensemble Policies via Symbolic Search}
\author {
    Marcel Schubert\textsuperscript{\rm 1},
    Marcel Steinmetz\textsuperscript{\rm 2},
    Daniel H\"{o}ller\textsuperscript{\rm 1}
}
\affiliations {
    \textsuperscript{\rm 1}Saarland University, Saarland Informatics Campus, Saarbrücken, Germany\\
    \textsuperscript{\rm 2}LAAS-CNRS, Toulouse, France\\
    schubert@cs.uni-saarland.de, marcel.steinmetz@cnrs.fr, hoeller@cs.uni-saarland.de
}

\usepackage{stmaryrd}
\SetSymbolFont{stmry}{bold}{U}{stmry}{m}{n} %
\usepackage{xparse}
\usepackage{amsmath}
\usepackage{amssymb}
\usepackage{mathtools}
\usepackage{amsthm}
\usepackage{thmtools}

\newtheorem{theorem}{Theorem}

\usepackage{tikz}
\usetikzlibrary{shapes.geometric, arrows, positioning,decorations.pathreplacing,arrows.meta}
\usepackage{forest}
\usepackage[dvipsnames]{xcolor}
\usepackage{booktabs}
\usepackage{multirow}

\newcommand{\comment}[1]{\textbf{\textcolor{blue}{/* #1 */}}}

\newcommand{\defined}[1]{\textbf{#1}}

\DeclareMathOperator{\argmax}{argmax}
\newcommand{\reals}{\mathbb{R}}
\newcommand{\tuple}[1]{\langle #1 \rangle}
\newcommand{\AlgInput}[1]{\textbf{Input:} #1}
\newcommand{\AlgOutput}[1]{\textbf{Output:} #1}
\newcommand{\lts}{\Theta}
\newcommand{\policy}{\pi}
\newcommand{\vars}{\mathcal{V}}
\newcommand{\labs}{\mathcal{A}}
\newcommand{\states}{\mathcal{S}}
\newcommand{\trans}{\mathcal{T}}
\DeclareDocumentCommand{\PR}{e{^}d()}{\mathtt{PR}\IfValueTF{#1}{^{#1}}{^{\policy}}\IfValueT{#2}{_{#2}}}
\DeclareDocumentCommand{\TR}{d()}{\mathtt{TR}\IfValueT{#1}{_{#1}}}
\newcommand{\pr}{\mathit{PR}}
\newcommand{\Preg}{\mathtt{P}}
\newcommand{\zeroBdd}{\mathtt{0}}
\newcommand{\oneBdd}{\mathtt{1}}
\newcommand{\tree}{T}
\usepackage{bm}
\newcommand{\ensemble}{{\bm{T}}}
\newcommand{\allleafs}{\mathrm{al}}
\newcommand{\intervalbounds}{\mathrm{ib}}
\newcommand{\pairwise}{\mathrm{pw}}

\DeclareMathOperator{\ITE}{\mathtt{ITE}}
\DeclareMathOperator{\BDD}{\mathtt{BDD}}

\DeclareMathOperator{\image}{\mathtt{image}}

\DeclareMathOperator{\apply}{\mathtt{apply}}

\newcommand{\circledequal}{%
  \mathrel{%
    \scalebox{0.75}{%
      \raisebox{1.5pt}{%
        $\vcenter{\hbox{\ooalign{%
          \hfil$\bigcirc$\hfil\cr
          \hfil$=$\hfil\cr
        }}}$%
      }%
    }%
  }%
}

\newcommand{\circledneq}{%
  \mathrel{%
    \scalebox{0.75}{%
      \raisebox{1.5pt}{%
        $\vcenter{\hbox{\ooalign{%
          \hfil$\bigcirc$\hfil\cr
          \hfil$\neq$\hfil\cr
        }}}$%
      }%
    }%
  }%
}

\newcommand{\bddMinus}{\circleddash}
\newcommand{\bddUnion}{\ovee}
\newcommand{\bddIntersect}{\owedge}
\newcommand{\bddEqual}{\circledequal}
\newcommand{\bddNeq}{\circledneq}

\newcommand{\carrier}{\mathcal{Y}}
\newcommand{\bools}{\mathbb{B}}%
\DeclareMathOperator{\bbox}{box}
\newcommand{\leaves}{\mathcal{L}}
\DeclareMathOperator{\classify}{Resolve}
\DeclareMathOperator{\refine}{Refine}
\DeclareMathOperator{\computepr}{ComputePR}

\newcommand{\reached}{\mathtt{S}}
\newcommand{\frontier}{\mathtt{F}}
\newcommand{\Region}{\mathtt{B}}
\newcommand{\add}{\mathtt{A}}
\newcommand{\nodes}{{\bm{N}}}

\newtheorem{definition}{Definition}
\newtheorem{proposition}{Proposition}

\tikzset{
  node/.style={circle, draw, minimum size=1.8em, inner sep=2pt},
  terminal/.style={rectangle, draw, minimum size=1.6em, inner sep=2pt},
  edge/.style={->, >=Stealth, thick},
  edge0/.style={edge, dashed}, %
  edge1/.style={edge},         %
}

\providecommand{\extname}{appendix}
\providecommand{\extlink}{\link{Code}{https://doi.org/10.5281/zenodo.25094681}}
\begin{document}

\maketitle

\begin{abstract}

Decision-tree ensembles are a powerful alternative to neural networks for learning policies in non-deterministic planning.
Compared to neural policies, they are more amenable to formal safety verification, but scalability remains a major bottleneck.
We present a novel tree-ensemble policy verification algorithm based on a compact BDD-based symbolic representation of the policy-reachable states.
Our key insight is that this representation can be computed efficiently by constructing BDD representations of the policy's decision \emph{regions}, which can then be married with established symbolic search techniques.
Experiments on standard benchmarks show that interleaving symbolic search with an incremental policy-region construction constrained by the search frontier yields a tree-ensemble policy verification approach that outperforms the current state of the art on discrete planning tasks.

\end{abstract}

\begin{links}
    \extlink
\end{links}

\renewcommand{\comment}[1]{}

\section{Introduction}

A \emph{policy} represents a solution to a planning task by specifying, for each state, the action to take in order to achieve the task's goal.
Learning policies solving planning tasks from data has become a major strand of planning research today \cite[e.g.,][]{toyer:etal:jair-20,karia:srivastava:aaai-21,StahlbergBG22,PallaganiMSRHML23,rosetti:etal:icaps-24}.
While most of those works use neural networks as the core policy representation, a recent study \cite{jain24} has shown empirically that decision-tree ensembles \cite{Breiman01,ChenG16} constitute a very powerful alternative.
A major drawback of the ML-based policies, however, is that they usually do not come with rigorous guarantees about their behavior, which is prohibitive especially in safety-critical environments.

An increasingly large body of research addresses this problem through \emph{safety verification} \cite[e.g.,][]{TranYLMNXBJ20,BacciP22,vea22,0001LDL23,RossiBCP24}, which formally proves that policy execution from a given set of possible initial states is guaranteed to never violate a safety condition.
However, policy verification is computationally challenging due to an exponentially large search space, a difficulty that is further amplified in non-deterministic environments where the effects of actions may be uncertain.

To cope with this large space, previous work introduced \emph{policy predicate abstraction} (PPA) \cite{vea22,jain24}.
Predicate abstraction clusters sets of concrete states into abstract states, and analyzes policy behavior over the resulting, much smaller abstract state space.
However, constructing this abstraction is expensive, necessitating solving an NP-hard classifier-robustness problem \cite{KatzHIJLLSTWZDK19,devos21} for each pair of abstract states.

In this work, we develop an alternative verification algorithm based on symbolic search, a standard technique in planning \cite{Kissmann_Edelkamp_2011,torralba} and model checking \cite{McMillan93}.
The main idea is to represent the policy-reachable states \emph{exactly}, yet in a succinct form using binary decision diagrams (BDDs) \cite{bryant86}.
Symbolic search computes this representation incrementally: at iteration $i$, it applies an \emph{image} operation to the current search frontier, the states reached for the first time in the previous iteration; the successors not reached before become the frontier of the next iteration.
As opposed to traditional symbolic search, we require a policy-restricted image operation that considers only those frontier-leaving transitions \emph{selected by the policy}.
The key challenge lies in filtering the transitions without considering the potentially exponentially many states in the frontier individually.

We show that a suitable image operation can be obtained by precomputing the \emph{policy regions} -- BDDs representing, for each action, the states in which the policy selects it.
The policy-restricted image combines the standard image operation with intersecting the frontier with the relevant policy region.
Constructing the complete set of policy regions can be expensive, so we further develop incremental construction methods that expand them alongside the frontier during symbolic search.
We evaluate our approach against the state-of-the-art PPA verification on the commonly-used verification benchmark set.
The results show that our method needs less time for verification and can verify more policies than PPA.
\section{Background}

In this section we give the necessary background.

\subsection{Planning \& Reach-Avoid Objective}

We consider fully observable non-deterministic (FOND) planning \cite{CimattiPRT03} with bounded integer state variables $\vars$ and actions based on linear integer arithmetic.
The \defined{state space} is a non-deterministic transition system $\lts = \tuple{\states, \labs, \trans}$ with \defined{states} $\states$, \defined{action labels} $\labs$, and \defined{transitions} $\trans \subseteq \states \times \labs \times \states$.
A state $s \in \states$ assigns each variable $x \in \vars$ a value $s[x]$ from its domain.
Note that there might be multiple transitions $\tuple{s, a, t} \in \trans$ and $\tuple{s, a, t'} \in \trans$ where $t \neq t'$.
$\lts$ is finite but extremely large; it is in general exponential in the size of the planning task description.
Details of the planning task formalism are not important in the following.
A $\lts$-\defined{path} is a sequence $s_0, a_0, s_1, a_1, \dots, s_n$ such that $\tuple{s_i, a_{i}, s_{i+1}} \in \trans$ for all $0 \leq i < n$.

\defined{Linear conditions} are Boolean combinations of linear constraints over the state variables.
A \defined{reach-avoid property} \cite{Vinzent24AppFilter,jain24} is given by a triple $\Phi = \tuple{\phi_0, \phi_R, \phi_U}$ of linear conditions. $\phi_0$ identifies the possible \defined{initial states}, $\phi_R$ is the \defined{reach condition}, and $\phi_U$ is the \defined{unsafety condition}.
We say that the transition system $\lts$ is \defined{unsafe} if there exists a $\lts$-path $s_0, a_0, \dots, s_n$ from an initial state $s_0 \models \phi_0$ to some unsafe state $s_n \models \phi_U$ that does not pass through the reach states, i.e., $s_i \not\models \phi_R$ for all $0 \leq i < n$.
If such a path does not exist, we say that $\lts$ is \defined{safe}.

A \defined{policy} is a function $\policy: \states \to \labs$ mapping states to action labels.
The policy $\policy$ induces the \defined{policy-restricted state space} $\lts^{\policy} = \tuple{\states, \labs, \trans^{\policy}}$ over the same states and action labels and $\trans^{\policy} := \{ \tuple{s, a, s'} \mid \tuple{s, a, s'} \in \trans, \policy(s) = a\}$.
If $\trans$ contains no transition $\tuple{s, \policy(s), s'}$, then $s$ has no outgoing transitions in $\lts^{\policy}$, i.e., execution ends in $s$.
The policy is \defined{safe} if the policy-restricted state space $\lts^{\policy}$ is safe.
\defined{Policy safety verification} is the problem of, given a policy and a reach-avoid property, determining whether the policy is safe.

\subsection{Tree-Ensemble Policy}

We deal with policies represented by decision-tree ensembles \cite{Breiman01,ChenG16}.
A \defined{decision tree} $\tree$ is a rooted binary tree.
Each internal node $N$ has a \defined{split} $x_N < \alpha_N$, with a state variable $x_N \in \vars$ and a threshold $\alpha_N \in \reals$, and two children $N_<$ and $N_\ge$.
Each leaf $N$ has a \defined{score vector} $\nu_N \in \reals^{\labs}$, a function assigning each action label $a$ a score $\nu_N[a]$.
A state $s$ is evaluated by starting at the root and moving from each internal node $N$ to $N_<$ if $s[x_N] < \alpha_N$, and to $N_\ge$ otherwise; $\tree(s)$ is the score vector of the leaf reached.
Generalizing the box of a leaf of \citet{devos21}, the \defined{box} $\bbox(N) \subseteq \states$ of a node $N$ conjoins the split conditions on the path from the root to $N$; it is the set of states whose evaluation passes through $N$.
A \defined{tree ensemble} $\ensemble = \tuple{\tree_1, \dots, \tree_n}$ sums its trees, $\ensemble(s) = \sum_{i = 1}^{n} \tree_i(s)$.\footnote{A constant base score, as in gradient boosting, is a tree consisting of a single leaf.}
It induces the policy $\policy^{\ensemble}(s) = \argmax_{a \in \labs} \ensemble(s)[a]$, where $\argmax$ breaks ties in favor of the label declared first in the planning task.

\subsection{Symbolic Search}

A \defined{binary decision diagram (BDD)} \cite{bryant86} represents a Boolean function $F: \bools^k \to \bools$ via a rooted directed acyclic graph with two terminal nodes $0$ and $1$.
Each internal node is annotated with a Boolean variable and has a low and a high child.
A BDD is evaluated by starting at the root and moving to the low child if the variable is \emph{false} and to the high child otherwise.
The BDD representation of $F$ can be exponentially smaller than a tabular representation of $F$.
There are polynomial time (in the size of the BDDs) implementations for many BDD operations.
In the following, we will make use of four such operations: union $\bddUnion$, intersection $\bddIntersect$, difference $\bddMinus$, and equality $\bddEqual$.

\defined{Algebraic decision diagrams (ADDs)} \cite{bahar93} are a generalization of BDDs that allow more than two terminal nodes. They can thus represent functions $\bools^k \to \carrier$ with finite range for arbitrary (even infinite) sets $\carrier$.
Operations on terminal values lift to ADDs via $\apply$: for a function $f$ on terminal values, the \emph{monadic} $\apply(f, \add)$ represents $x \mapsto f(\add(x))$, and for a binary operation $\circ$, $\apply(\circ, \add, \add')$ represents $x \mapsto \add(x) \circ \add'(x)$.

\defined{Symbolic search} \cite{McMillan93,torralba} is a search technique that explores state spaces by operating on sets of states represented as BDDs over the bits of the state variables' values \cite[e.g.,][]{Parker03}.
A set of states $S \subseteq \states$ is represented by its characteristic function $\reached\colon \states \to \bools$ where $\reached(s) = 1$ if $s\in S$ and $0$ otherwise.
For a linear condition $\phi$, we write $\BDD(\phi)$ for the BDD of the states satisfying $\phi$ \cite{BartzisBultan}.
Similarly, the transition relation of the state space $\lts$ is represented via the characteristic functions $\TR(a): \states \times \states \to \bools$, one for each action label $a \in \labs$, where ${\TR(a)}(s, s') = 1$ if $\tuple{s, a, s'} \in \trans$.
The $\image$ operator takes the canonical representations of a set of states $\reached$ and the transition relation $\TR(a)$ for a label $a$ and computes the canonical representation of the successors for this label, i.e., $\reached' = \image(\reached, \TR(a))$ where $\reached'(s') = 1$ iff $\reached(s) = 1$ and ${\TR(a)}(s, s') = 1$ for some $s$.
In the following, we will consistently use \texttt{monospace} as an indicator for canonical functions and operations producing such functions.
Symbolic search repeatedly applies the $\image$ operator to the \emph{frontier}, the states reached for the first time in the previous step, beginning with the initial states, until a termination condition is satisfied.
Importantly, the runtime of every operation of symbolic search depends solely on the BDD's size, and not the actual number of reached states, which makes the search highly efficient if the BDD remains compact.
\section{Policy Verification via Symbolic Search}

In the following, we will develop a symbolic search algorithm for verifying whether a given policy $\policy$ is safe.
The key challenge is adapting the image operation to $\image^{\policy}$ in order to explore the policy-restricted state space in place of the full state space.
More specifically, $\image^{\policy}$ needs to ensure that the image of states $S$ and label $a$ includes a successor state $s'$ iff there is a transition $\tuple{s, a, s'} \in \trans$ from some $s \in S$ \emph{where the policy chooses $a$}, $\policy(s) = a$.
Consider the following set:
\begin{definition}[Policy Region]
  The \defined{policy region} of an action label $a \in \labs$ under a policy $\pi\colon \states \to \labs$ is the set of states $\pr^{\policy}(a) = \{s \in \states \mid \pi(s) = a\}$. We denote its characteristic function by ${\PR^{\policy}(a)}$.
\end{definition}
In other words, the policy region of a label identifies all states that map to the given label under the policy.
Computing (efficiently) the policy regions is obviously non-trivial.
In particular, when treating the policy as a black-box, computing the policy regions degenerates to evaluating the policy for each state in the state space, which is infeasible.
We defer the construction to the next section.

Assuming that we have access to this representation, adapting the image operator becomes easy.
Given the reached states $S$ and a label $a$, the computation of the image of $S$ under $a$ in the policy-restricted state space boils down to computing the image of the projected state set $S \cap \pr^{\policy}(a)$ under the label $a$ in the full state space.
If the sets $S$ and $\pr^{\policy}(a)$ are both represented as BDDs, their intersection is a standard BDD operation and the final image can be subsequently computed via the traditional $\image$ operator.

\begin{algorithm}[t]
  \caption{Policy Verification via Symbolic Search}

  \AlgInput{
    Reach-avoid property $\tuple{\phi_0, \phi_R, \phi_U}$,
    canonical representations of the transition relations ${\TR(a)}$ and
    policy regions ${\PR^{\policy}(a)}$
    for all $a \in \labs$.
  }

  \AlgOutput{
    \textit{safe} if $\policy$ is safe, \textit{unsafe} otherwise
  }

  \begin{algorithmic}[1]
    \State $\reached_0 \gets \BDD(\phi_0)$; $\frontier_0 \gets \reached_0$; $i \gets 0$
    \Repeat
      \If{$\frontier_i \bddIntersect \BDD(\phi_U) \bddNeq \zeroBdd$}
        \State \Return{\textit{unsafe}}
      \EndIf
      \State $\mathtt{X}_i \gets \frontier_{i} \bddMinus \BDD(\phi_R)$; $\mathtt{Y} \gets \zeroBdd$
      \ForAll{$a \in \labs$}
        \State $\mathtt{Y} \gets \mathtt{Y} \bddUnion \image(\mathtt{X}_i \bddIntersect {\PR^{\policy}(a)}, {\TR(a)})$
      \EndFor
      \State $\frontier_{i+1} \gets \mathtt{Y} \bddMinus \reached_i$; $\reached_{i+1} \gets \reached_i \bddUnion \frontier_{i+1}$
      \State $i \gets i+1$
    \Until{$\frontier_i \bddEqual \zeroBdd$}
    \State \Return{\textit{safe}}
  \end{algorithmic}
  \label{alg:verification_forward}
\end{algorithm}

Algorithm~\ref{alg:verification_forward} sketches the overall symbolic policy-verification algorithm.
$\reached_i$ are the states reached in the first $i$ iterations, and the frontier $\frontier_i$ are those reached for the first time in iteration $i$; both are initialized to the set of initial states.
Each iteration starts with checking the frontier for unsafe states.
If there are, the reach-avoid property is violated and we can stop.
Otherwise, we remove from $\frontier_i$ the states satisfying $\phi_R$, which must not be expanded.
The set of successors for the remaining states $\mathtt{X}_i$ is computed by taking the union of successors for each label.
To ensure computing only successors in the policy-restricted state space, the computation for label $a$ applies the original $\image$ operator only on the subset of states where $\pi$ indeed selects that label.
The successors not reached before form the next frontier.
Expanding only the frontier suffices, as the other states in $\reached_i$ were expanded before; expanding any set between $\mathtt{X}_i$ and $\reached_i \bddMinus \BDD(\phi_R)$ yields the same result.
When the frontier becomes empty, all policy-reachable states have been explored; the method proved that the policy is safe and terminates.

\begin{theorem}
  Algorithm \ref{alg:verification_forward} always terminates, and returns \textit{safe} if and only if the policy is safe.
\end{theorem}
\begin{proof}
  It follows inductively that $\reached_i$ represents the states reachable from the initial states in the policy-restricted state space in at most $i$ steps, while ignoring $\phi_R$-leaving transitions, and that $\frontier_i$ represents those not reachable in fewer steps.
  Termination is guaranteed since there are finitely many states and $\reached_i$ grows strictly as long as $\frontier_i \bddNeq \zeroBdd$.
  Suppose there is an unsafe path with length $n$.
  Its last state lies in $\reached_n$, hence in $\frontier_j$ for some $j \leq n$, so the intersection check $\frontier_j \bddIntersect \BDD(\phi_U) \bddNeq \zeroBdd$ will be satisfied in iteration $j$ at the latest, yielding the expected algorithm response.
  Vice versa, if $\frontier_i \bddIntersect \BDD(\phi_U) \bddNeq \zeroBdd$ is satisfied at some iteration $i$, it immediately follows that there is an unsafe path from an initial state, which does not pass through $\phi_R$.
\end{proof}

Since $\reached_i$ contains exactly the states reachable within $i$ steps without passing through $\phi_R$, the method reports unsafety in the first iteration in which an unsafe state is reachable, i.e., it detects shortest unsafe paths.
\section{Tree-Ensemble Policy Regions}

Algorithm \ref{alg:verification_forward} requires the policy regions in form of BDDs.
This section presents two alternative approaches for computing them for tree-ensemble policies, exploiting the tree-ensemble structure for efficiency.
For the remainder of this section, we assume that $\ensemble$ is an arbitrary but fixed tree ensemble and write $\policy$ for $\policy^\ensemble$.

\subsection{Policy Regions by Detour via ADDs} \label{sec:ADDs}

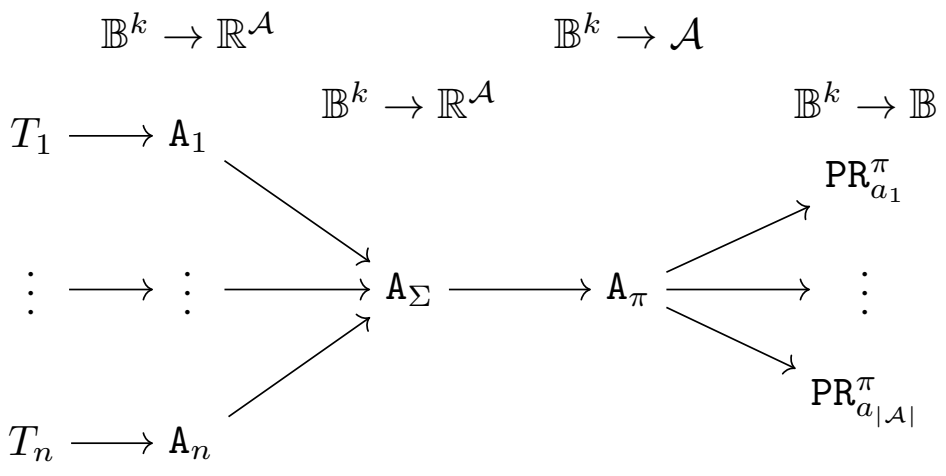
\begin{figure}

  \centering
  \scalebox{0.8}{
          \begin{tikzpicture}
            \tikzstyle{node} = [circle, fill=gray!50,  inner sep=0pt]
            \tikzstyle{leaf} = [rectangle, inner sep=2pt, fill=gray!30]

            \node (T1) {$T_1$};
            \node [below=1cm] (Tdots) at (T1) {\phantom{$T_1$}};
            \node at (Tdots) {\rotatebox{90}{$\cdots$}};
            \node [below=1cm] (Tn) at (Tdots) {$T_n$};

            \node [right=1cm] (A1) at (T1) {$\add_1$};
            \draw[->] (T1) -- (A1);
            \node [right=1cm] (Adots) at (Tdots) {\phantom{$\add_1$}};
            \node at (Adots) {\rotatebox{90}{$\cdots$}};
            \draw[->] (Tdots) -- (Adots);
            \node [right=1cm] (An) at (Tn) {$\add_n$};
            \draw[->] (Tn) -- (An);
            \node [above=0.6cm] (domain) at (A1) {$\bools^k \to \reals^{\labs}$};

            \node [right=1.5cm] (ASigma) at (Adots) {$\add_\Sigma$};
            \node [below=0.3cm] at (ASigma |- domain) {$\bools^k \to \reals^{\labs}$};
            \draw[->] (A1) -- (ASigma);
            \draw[->] (Adots) -- (ASigma);
            \draw[->] (An) -- (ASigma);

            \node [right=1.5cm] (Api) at (ASigma) {$\add_\pi$};
            \node at (Api |- domain) {$\bools^k \to \labs$};
            \draw[->] (ASigma) -- (Api);

            \node [right=1.5cm] (pidots) at (Api) {\phantom{$\PR(a_1)$}};
            \node at (pidots) {\rotatebox{90}{$\cdots$}};
            \node [above=0.6cm] (pi1) at (pidots) {$\PR(a_1)$};
            \node [below=0.6cm] (piL) at (pidots) {$\PR(a_{|\labs|})$};
            \node [below=0.3cm] at (pi1 |- domain) {$\bools^k \to \bools$};
            \draw[->] (Api) -- (pi1);
            \draw[->] (Api) -- (pidots);
            \draw[->] (Api) -- (piL);
          \end{tikzpicture}
        }

          \caption{Policy region computation using ADDs.}\label{fig:adds}
        \end{figure}

Our first approach adapts the algebraic aggregation of random forests by \citet{GossenS21}, who sum per-tree class-vote vectors in ADDs and take a majority vote at the end: we compile each decision tree into an ADD over score vectors, sum these ADDs, and apply the policy's argmax to the terminals (Figure~\ref{fig:adds}).
Unlike their diagrams, which branch on the split conditions, ours branch on the bits of the state variables.

A tree is compiled bottom-up: a leaf $N$ becomes the terminal $\add_N$ with value $\nu_N$, and an internal node $N$ becomes $\add_N = \ITE(\BDD(x_N < \alpha_N), \add_{N_<}, \add_{N_\ge})$, where $\ITE$ is the standard if-then-else operation.
Summing the ADDs $\add_1, \dots, \add_n$ of the roots by vector addition, i.e., with $\apply(+, \cdot, \cdot)$, yields $\add_\Sigma$, which maps each state $s$ (in its bit representation) to $\ensemble(s) \in \reals^{\labs}$.
Two monadic $\apply$ steps then yield the policy regions.
First, $\add_\pi = \apply(\nu \mapsto \argmax_{a \in \labs} \nu[a], \add_\Sigma)$ maps each state $s$ to $\policy(s) \in \labs$.
Second, for each label $a \in \labs$, applying to $\add_\pi$ the function that maps $a$ to $1$ and all other labels to $0$ gives the policy region BDD $\PR(a)$.

\subsection{Policy Regions by Input Region Refinement} \label{sec:ec}

ADDs were an obvious candidate given their similarities with tree ensembles.
However, our experiments show that the intermediate ADD representations often blow up, exhausting the available memory.
This is a known ADD issue with many distinct terminals, which can be expected for complex functions like tree ensembles.
Our second approach relies on BDDs entirely: it descends the trees of the ensemble jointly, partitioning the state space into boxes until the policy's output is determined on each box, which then becomes part of that label's policy region.
The descent is based on tuples of nodes, one from each tree.
\begin{definition}[Node combination]
  A \defined{node combination} $\nodes = \tuple{N_1, \dots, N_n}$ picks a node $N_i$ from each tree $\tree_i$; generalizing the box of a set of leaves of \citet{devos21}, its box is $\bbox(\nodes) := \bbox(N_1) \cap \dots \cap \bbox(N_n)$.
\end{definition}
We write $\leaves(N)$ for the leaves below a node $N$ ($N$ itself if it is a leaf).
A \defined{leaf combination} $\bm{l} = \tuple{l_1, \dots, l_n}$ is a node combination of leaves; its score vector is $\nu_{\bm{l}} := \sum_{i = 1}^{n} \nu_{l_i}$, and $\ensemble(s) = \nu_{\bm{l}}$ for all $s \in \bbox(\bm{l})$.
The leaf combinations below $\nodes$ are $\leaves(\nodes) := \leaves(N_1) \times \dots \times \leaves(N_n)$ and every state in $\bbox(\nodes)$ lies in the box of exactly one of them.
Boxes of leaf combinations may be empty, as the splits on the paths to different leaves may contradict each other. The leaf combinations with a non-empty box are the \defined{output configurations} of \citet{devos21}.
We write $\Region_{\nodes}$ for the BDD of $\bbox(\nodes)$.

Algorithm~\ref{alg:compute_pr} computes the policy regions by partitioning the state space with two operations:
(1) \defined{resolving} the action label of a node combination $\nodes$, i.e., determining whether there is a unique label $a$ such that $\policy(s) = a$ for all $s \in \bbox(\nodes)$, in which case $\bbox(\nodes)$ is part of the policy region of $a$; and
(2) \defined{refining} $\nodes$ into two node combinations whose boxes are disjoint and together form $\bbox(\nodes)$, when no unique label can be resolved yet.
It maintains a set $O$ of open node combinations, initially $\{\ensemble\}$, the ensemble as the node combination of its roots, whose box is $\states$.
Each call processes the open node combinations whose box intersects a given set of states $\mathtt{X}$, until none is left; those whose box is disjoint from $\mathtt{X}$ remain open.
Node combinations with an empty box are discarded.
Computing all policy regions at once is a single call with $\mathtt{X} = \oneBdd$; the incremental computation below uses other sets $\mathtt{X}$ to compute only what the search needs.
We next specify the two operations formally, before showing the correctness of the overall construction.

\begin{algorithm}[t]
    \caption{$\computepr$}
    \label{alg:compute_pr}
    \AlgInput{BDD $\mathtt{X}$ of a set of states}\\
    \textbf{State:} open node combinations $O$, initially $\{\ensemble\}$; BDDs $\Preg_a$, initially $\zeroBdd$, for all $a \in \labs$\\
    \AlgOutput{$\Preg_a$ for all $a \in \labs$, agreeing with $\PR(a)$ on $\mathtt{X}$}
    \begin{algorithmic}[1]
        \While{some $\nodes \in O$ has $\Region_{\nodes} \bddIntersect \mathtt{X} \bddNeq \zeroBdd$}
            \State $O \gets O \setminus \{\nodes\}$
            \If{$\classify(\nodes) = a \neq \bot$}
                \State $\Preg_a \gets \Preg_a \bddUnion \Region_{\nodes}$
            \Else
                \State $\nodes_<, \nodes_\ge \gets \refine(\nodes)$
                \State $O \gets O \cup \{\nodes' \in \{\nodes_<, \nodes_\ge\} \mid \Region_{\nodes'} \bddNeq \zeroBdd\}$
            \EndIf
        \EndWhile
        \State \Return $\Preg_a$ for all $a \in \labs$
    \end{algorithmic}
\end{algorithm}

\paragraph{Resolve.}

When there is a unique action label $a$ such that all states in the box of the current node combination $\nodes$ map to that label, we know that $\bbox(\nodes)$ must be part of the policy region for $a$ and can terminate the exploration of $\nodes$.
Formally:
\begin{definition}[Label resolver]\label{def:label_resolver}
  A \defined{label resolver} $\classify$ is a partial function mapping node combinations to action labels that is defined on all leaf combinations. If $\classify(\nodes)$ is not defined, we also write $\classify(\nodes) = \bot$.
  $\classify$ is \defined{sound} if $\classify(\nodes) = a$ implies $\policy(s) = a$ for all $s \in \bbox(\nodes)$.
\end{definition}
We will present different label resolvers below.

\paragraph{Refine.}

For a node combination $\nodes$ that is not a leaf combination, $\refine(\nodes)$ selects an internal node $N = N_i$ of $\nodes$ and returns the two node combinations $\nodes_<$ and $\nodes_\ge$ that replace $N$ by its children $N_<$ and $N_\ge$.
How $N$ is chosen is the \defined{refinement strategy}, e.g., \defined{depth-first}, refining the first tree that has not reached a leaf yet, or \defined{round-robin}, cycling through the trees.
It does not affect correctness, but it affects performance, as it determines how early empty boxes are pruned and how early the resolver succeeds.

\begin{proposition}[Refinement]
    \label{prop:refine}
    For $\refine(\nodes) = \nodes_<, \nodes_\ge$: $\bbox(\nodes) = \bbox(\nodes_<) \uplus \bbox(\nodes_\ge)$, and $\leaves(\nodes_<)$ and $\leaves(\nodes_\ge)$ partition $\leaves(\nodes)$.
\end{proposition}
\begin{proof}
  Let $N = N_i$ be the refined node.
  Since $\bbox(N_<) = \bbox(N) \cap \{s \mid s[x_N] < \alpha_N\}$ and $\bbox(N_\ge) = \bbox(N) \cap \{s \mid s[x_N] \ge \alpha_N\}$, $\bbox(N)$ is the disjoint union of $\bbox(N_<)$ and $\bbox(N_\ge)$; as $\nodes_<$ and $\nodes_\ge$ agree with $\nodes$ elsewhere, so is $\bbox(\nodes)$ of $\bbox(\nodes_<)$ and $\bbox(\nodes_\ge)$.
  Likewise, $\leaves(N_<)$ and $\leaves(N_\ge)$ partition $\leaves(N)$.
\end{proof}

Algorithm~\ref{alg:compute_pr} uses boxes only to test whether they are empty or intersect $\mathtt{X}$, and to add them to some $\Preg_a$.
When computing all policy regions at once, i.e., with $\mathtt{X} = \oneBdd$, the intersection test is redundant, as boxes in $O$ are never empty.
Boxes can then be kept as one interval per state variable, where emptiness is trivial to test, building $\Region_{\nodes}$ only when $\nodes$ is resolved.
For arbitrary $\mathtt{X}$, the intersection test requires the BDDs, so they are kept as such, with $\Region_{\nodes_<} = \Region_{\nodes} \bddIntersect \BDD(x_N < \alpha_N)$ and $\Region_{\nodes_\ge} = \Region_{\nodes} \bddMinus \BDD(x_N < \alpha_N)$.

\paragraph{Correctness of Algorithm \ref{alg:compute_pr}.}

\begin{theorem}[Correctness of $\computepr$]
\label{thm:compute_pr}
  If $\classify$ is sound, every call of $\computepr(\mathtt{X})$ terminates, and afterwards $\Preg_a \bddIntersect \mathtt{X}$ is the BDD of $\{s \in X \mid \policy(s) = a\}$ for all $a \in \labs$, where $X$ is the set represented by $\mathtt{X}$.
\end{theorem}
\begin{proof}
  Let $P_a$ be the set represented by $\Preg_a$.
  Throughout, (I1) the boxes of the open node combinations and the sets $P_a$, $a \in \labs$, are pairwise disjoint, and their union is $\states$, and (I2) $\policy(s) = a$ for all $s \in P_a$.
  Both hold initially, as $O = \{\ensemble\}$ with $\bbox(\ensemble) = \states$ and all $P_a$ are empty.
  Resolving $\nodes$ to $a$ moves $\bbox(\nodes)$ from $O$ to $P_a$, preserving (I1), and (I2) by soundness.
  Refining $\nodes$ replaces it by those of $\nodes_<$ and $\nodes_\ge$ with a non-empty box, preserving (I1) by Prop.~\ref{prop:refine}, as empty boxes affect neither the union nor disjointness.
  Refining is always possible when needed: a node combination that is not resolved is not a leaf combination, by the definition of a label resolver.
  For termination, each step decreases $\sum_{\nodes \in O} (2|\leaves(\nodes)| - 1) \ge 0$: resolving removes a summand, and refining replaces $2m - 1$ by at most $(2m_< - 1) + (2m_\ge - 1) = 2m - 2$, where $m = |\leaves(\nodes)| = |\leaves(\nodes_<)| + |\leaves(\nodes_\ge)| = m_< + m_\ge$ by Prop.~\ref{prop:refine}.
  When the call returns, no open box intersects $X$, so by (I1) $X \subseteq \bigcup_a P_a$, and by (I1) and (I2) $P_a \cap X = \{s \in X \mid \policy(s) = a\}$.
\end{proof}

In particular, the single call $\computepr(\oneBdd)$ yields $\Preg_a \bddEqual \PR(a)$ for all $a \in \labs$.

\paragraph{Label resolvers.}
We now propose three sound label resolvers.
Ideally, we would like the label resolver to determine the policy output as early as possible, avoiding as many refinements as possible.
The ideal label resolver achieving this is $\classify^*(\nodes) = a \iff \forall s \in \bbox(\nodes): \policy(s) = a$.
However, computing this is NP-hard \cite{devos21}, making it practically infeasible.
Instead, we resolve $\nodes$ to $a$ once $a$ has a strictly higher score than every other label in every leaf combination $\bm{l} \in \leaves(\nodes)$, including combinations with an empty box.
This is sound: every state of $\bbox(\nodes)$ lies in the box of some leaf combination in $\leaves(\nodes)$, where $a$ is the unique maximum, so the tie-breaking rule does not matter.
Our three resolvers differ in how precisely they check this condition, and all of them decide by exact evaluation once $\nodes$ is a leaf combination.

\begin{definition}[All-leaf, interval, and pairwise resolvers]\label{def:resolvers}
  Let $\nodes$ be a node combination.
  Each resolver is given by a condition $C(a, a')$ on pairs of labels and returns
  (1) the label $a$ with $C(a, a')$ for all $a' \neq a$, if there is one;
  else (2) $\argmax_{b \in \labs} \nu_{\nodes}[b]$ if $\nodes$ is a leaf combination;
  else (3) $\bot$.
  \begin{itemize}
    \item \defined{All-leaf} $\classify^{\allleafs}$: $C(a, a')$ is false (it decides only at leaf combinations).
    \item \defined{Interval} $\classify^{\intervalbounds}$: $C(a, a')$ is
      \[\min_{\bm{l} \in \leaves(\nodes)} \nu_{\bm{l}}[a] > \max_{\bm{l} \in \leaves(\nodes)} \nu_{\bm{l}}[a'].\]
    \item \defined{Pairwise} $\classify^{\pairwise}$: $C(a, a')$ is
      \[\min_{\bm{l} \in \leaves(\nodes)} \bigl(\nu_{\bm{l}}[a] - \nu_{\bm{l}}[a']\bigr) > 0.\]
  \end{itemize}
\end{definition}

\noindent
The pairwise condition holds exactly when $a$ has a strictly higher score than every other label in every leaf combination. It is thus the most precise condition that reasons about leaf combinations.
The interval condition is more conservative, as its minimum and maximum may come from different combinations.
All three resolvers are thus sound (proof in the \extname{}).

\begin{figure}[t]
\centering
\small
\begin{forest}
  for tree={draw, rounded corners=2pt, inner sep=1.5pt, l sep=3mm, s sep=4mm, align=center, edge={-}},
  where n children=0{draw=none}{}
  [{$P\colon x < 5$}
    [{$M\colon y < 2$}, edge label={node[midway, left]{$<$}}
      [{$l_1^1$\\$(6,4)$}, edge label={node[midway, left]{$<$}}]
      [{$l_1^2$\\$(2,0)$}, edge label={node[midway, right]{$\ge$}}]
    ]
    [{$l_1^3$\\$(0,3)$}, edge label={node[midway, right]{$\ge$}}]
  ]
\end{forest}
\hspace{2em}
\begin{forest}
  for tree={draw, rounded corners=2pt, inner sep=1.5pt, l sep=3mm, s sep=4mm, align=center, edge={-}},
  where n children=0{draw=none}{}
  [{$K\colon x < 3$}
    [{$l_2^1$\\$(2,0)$}, edge label={node[midway, left]{$<$}}]
    [{$l_2^2$\\$(0,1)$}, edge label={node[midway, right]{$\ge$}}]
  ]
\end{forest}

\medskip
\begin{tabular}{@{}lllc@{}}
  \toprule
  $\bm{l}$ & $\bbox(\bm{l})$ & $\nu_{\bm{l}}$ & $\argmax$ \\
  \midrule
  $\tuple{l_1^1, l_2^1}$ & $x < 3$, $y < 2$ & $(8,4)$ & $a$ \\
  $\tuple{l_1^1, l_2^2}$ & $3 \le x < 5$, $y < 2$ & $(6,5)$ & $a$ \\
  $\tuple{l_1^2, l_2^1}$ & $x < 3$, $y \ge 2$ & $(4,0)$ & $a$ \\
  $\tuple{l_1^2, l_2^2}$ & $3 \le x < 5$, $y \ge 2$ & $(2,1)$ & $a$ \\
  $\tuple{l_1^3, l_2^1}$ & $\emptyset$ & $(2,3)$ & $b$ \\
  $\tuple{l_1^3, l_2^2}$ & $x \ge 5$ & $(0,4)$ & $b$ \\
  \bottomrule
\end{tabular}
\caption{Example ensemble $\ensemble = \tuple{T_1, T_2}$ with labels $a, b$ and score vectors written as $(\nu[a], \nu[b])$ (top), and its leaf combinations (bottom).}
\label{fig:example}
\end{figure}
 
\paragraph{Example.}
Figure~\ref{fig:example} shows an ensemble of two trees over the state variables $x \in \{0, \dots, 9\}$ and $y \in \{0, \dots, 3\}$, with action labels $a$ and $b$, and its six leaf combinations; the box of $\tuple{l_1^3, l_2^1}$ is empty, as $x \ge 5$ contradicts $x < 3$.
$\computepr(\oneBdd)$ cannot resolve the roots $\tuple{P, K}$, as its leaf combinations select different labels, and refines $P$.
The four leaf combinations below $\tuple{M, K}$, with box $x < 5$, all give $a$ a higher score than $b$, so the pairwise resolver resolves $\tuple{M, K}$ to $a$ without refining $M$.
The interval resolver does not, as the minimum score of $a$, $2$ at $\tuple{l_1^2, l_2^2}$, does not exceed the maximum score of $b$, $5$ at $\tuple{l_1^1, l_2^2}$.
Both resolvers resolve $\tuple{l_1^3, K}$, with box $x \ge 5$, to $b$, also considering the empty combination $\tuple{l_1^3, l_2^1}$; the all-leaf resolver instead refines $K$, and $\tuple{l_1^3, l_2^1}$ is discarded.
Hence, $\pr^{\policy}(a) = \{s \mid s[x] < 5\}$ and $\pr^{\policy}(b) = \{s \mid s[x] \ge 5\}$.

\paragraph{Computing the bounds.}
Each bound is a sum of per-tree terms over the product $\leaves(\nodes)$, so it splits into per-tree extremes, e.g.,
$\min_{\bm{l} \in \leaves(\nodes)} (\nu_{\bm{l}}[a] - \nu_{\bm{l}}[a']) = \sum_{i = 1}^{n} \min_{l \in \leaves(N_i)} (\nu_l[a] - \nu_l[a'])$.
We precompute these for every node bottom-up (a leaf gives its value, an internal node the minimum or maximum of its children), so a resolver call sums one term per tree.
The pairwise resolver needs to test a single candidate: a label that passes also has a strictly higher score than every other label in the combination minimizing its own score, so it is the unique label maximizing $\min_{\bm{l} \in \leaves(\nodes)} \nu_{\bm{l}}[\cdot]$.
This reduces a call from $|\labs|^2$ to $|\labs|$ terms per tree.

\subsection{Incremental Policy Region Computation} \label{sec:incremental}

Computing the entire policy regions before search starts, with ADDs or with $\computepr(\oneBdd)$, typically takes longer than the search itself in our experiments, often by orders of magnitude, especially on the larger instances (see the \extname{}).

However, observe that Algorithm \ref{alg:verification_forward} only intersects the policy regions with the expanded states $\mathtt{X}_i$, i.e., the frontier without the $\phi_R$-states.
Iteration $i$ thus remains correct with any BDDs $\Preg_a$ that agree with the policy regions on $\mathtt{X}_i$, i.e., $\Preg_a \bddIntersect \mathtt{X}_i \bddEqual \PR(a) \bddIntersect \mathtt{X}_i$, in place of $\PR(a)$.
We exploit this observation by interleaving the policy region computation with the symbolic search, computing in each iteration only what is needed on $\mathtt{X}_i$.

We realize this in the ADD-based approach by computing $\add_\Sigma^{(i)} := (\add_1 \downarrow \mathtt{X}_i) + \dots + (\add_n \downarrow \mathtt{X}_i)$ in each iteration of symbolic search, where $\downarrow$ is the \texttt{constrain} operator of \citet{CoudertMadre90} and the tree ADDs $\add_1, \dots, \add_n$ are computed once.
Intuitively, the constrain operator typically produces smaller ADDs by permitting arbitrary behavior outside $\mathtt{X}_i$.
We then proceed as before to obtain such BDDs $\Preg_a$.
This approach has the advantage of avoiding the construction of the entire $\add_\Sigma$ up front, which, as discussed above, can blow up quickly.

In the input-region refinement approach, iteration $i$ of Algorithm~\ref{alg:verification_forward} calls $\computepr(\mathtt{X}_i)$, keeping the open node combinations and the BDDs $\Preg_a$ across iterations.
Every step of $\computepr$ preserves (I1) and (I2), so they still hold at the start of the next call, and the proof of Theorem~\ref{thm:compute_pr} applies to every call. Hence, they agree with the policy regions on $\mathtt{X}_i$.
Work done for earlier iterations is not repeated, open node combinations whose box is disjoint from the states expanded so far wait until a later iteration needs them, and parts of the state space the search never reaches are never refined.
The price is one scan of the open node combinations per iteration, testing each box for overlap with $\mathtt{X}_i$. On our benchmarks it can take a substantial share of the run time, up to about half on individual instances.
\newcommand{\vectorRep}[0]{defer-BDD}

\section{Experiments}

\newcommand{\OOM}{//}
\newcommand{\TLE}{---}
\newcommand{\safe}{\checkmark}
\newcommand{\unsafe}{\ensuremath{\times}}

\setlength{\tabcolsep}{4pt}
\renewcommand{\arraystretch}{0.65}

\begin{table*}[!t]
  \centering
  \scalebox{0.8}{%
  \begin{tabular}{lrccccc|ccccccccccc}
  
    \multicolumn{7}{c}{}& \multicolumn{6}{c}{\vectorRep{}} & \multicolumn{2}{c}{BDD} & \multicolumn{2}{c}{ADD} &  \multirow{3}{*}{\parbox{0.7cm}{PPA}}
    \\ \cmidrule(lr){8-13}\cmidrule(lr){14-15}\cmidrule(lr){16-17}
    \multicolumn{7}{c}{}& \multicolumn{2}{c}{all-leaf} & \multicolumn{2}{c}{interval} & \multicolumn{2}{c}{pairwise} &\multirow{2}{*}{pre} &  \multirow{2}{*}{inc}  & \multirow{2}{*}{pre} &  \multirow{2}{*}{inc} &
    \\
    \cmidrule(lr){8-9}\cmidrule(lr){10-11}\cmidrule(lr){12-13}
planning task
& policy & \#T & d & safe? & steps & goal & df & rr & df & rr & df & rr &  &  &  & \\
\midrule
\multirow{10}{*}{BW-4}& GB(16)-CI & 10 & 4 & \safe & 165 & 1.00 & 3 & 3 & 3 & 3 & 3 & 3 & 3 & 3 & \bfseries 3 & 4 & 5\\
& RF(16)-CI & 5 & 8 & \safe & 165 & 1.00 & 3 & \bfseries 3 & 3 & 3 & 3 & 3 & 3 & 3 & 3 & 4 & 5\\
& GB(32)-CA & 20 & 4 & \safe & 165 & 1.00 & 2 & 2 & 2 & 2 & 2 & 2 & 2 & 2 & \bfseries 2 & 2 & 8\\
& RF(32)-CA & 5 & 8 & \safe & 124 & 0.00 & 3 & 3 & 3 & \bfseries 3 & 3 & 3 & 4 & 3 & 3 & 4 & 5\\
& GB(32)-CI & 10 & 4 & \safe & 165 & 1.00 & 3 & 4 & 3 & 4 & 4 & 3 & 4 & \bfseries 3 & 3 & 4 & 4\\
& RF(32)-CI & 5 & 6 & \safe & 165 & 1.00 & 3 & \bfseries 3 & 3 & 3 & 3 & 3 & 3 & 3 & 3 & 4 & 5\\
& GB(64)-CA & 5 & 4 & \safe & 165 & 1.00 & 3 & 3 & \bfseries 3 & 3 & 3 & 3 & 3 & 3 & 3 & 4 & 12\\
& RF(64)-CA & 5 & 8 & \safe & 165 & 1.00 & 4 & 3 & 3 & 3 & \bfseries 3 & 3 & 4 & 3 & 3 & 5 & 8\\
& GB(64)-CI & 10 & 4 & \safe & 165 & 1.00 & 3 & 3 & 3 & 4 & 3 & 3 & 4 & \bfseries 3 & 3 & 4 & 11\\
& RF(64)-CI & 5 & 8 & \safe & 165 & 1.00 & 3 & \bfseries 3 & 3 & 3 & 3 & 3 & 3 & 3 & 3 & 4 & 6\\
\midrule
\multirow{4}{*}{BW-6}& GB(64)-CA & 20 & 8 & \safe & 79 & 0.96 & \TLE & \TLE & \TLE & \TLE & \TLE & \TLE & \OOM & 231 & \OOM & \bfseries 52 & 5742\\
& RF(64)-CA & 10 & 10 & \safe & 79 & 0.97 & 2666 & 2795 & 2169 & 1045 & 1900 & 664 & \OOM & \bfseries 4 & \OOM & 8 & 3756\\
& GB(64)-CI & 20 & 8 & \safe & 79 & 0.99 & 902 & 942 & 979 & 1075 & 950 & 1002 & 3108 & 4 & \OOM & \bfseries 4 & 107\\
& RF(64)-CI & 5 & 15 & \safe & 79 & 0.99 & 5 & 5 & 5 & 4 & 4 & 4 & 5 & \bfseries 4 & 22 & 9 & 34\\
\midrule
\multirow{4}{*}{BW-8}& GB(64)-CA & 20 & 8 & \safe\footnotemark[2] & 88\footnotemark[2] & 0.00 & \TLE & \TLE & \TLE & \TLE & \TLE & \TLE & \OOM & \OOM & \OOM & \OOM & \OOM\\
& RF(64)-CA & 5 & 6 & \safe & 38 & 0.00 & 4 & 4 & 4 & 4 & 4 & 4 & 4 & 4 & \bfseries 4 & 6 & \OOM\\
& GB(64)-CI & 30 & 8 & \safe & 79 & 0.65 & \TLE & \TLE & \TLE & \TLE & \TLE & \TLE & \OOM & 52 & \OOM & \bfseries 46 & 21584\\
& RF(64)-CI & 30 & 15 & \safe & 73 & 0.70 & 7635 & 7221 & 8108 & 7638 & 8213 & 7733 & \OOM & \bfseries 70 & \OOM & \OOM & \TLE\\
\midrule
\multirow{2}{*}{transport}& GB(16) & 10 & 4 & \unsafe & 1 & 0.77 & 17 & 19 & 7 & 12 & 5 & 7 & 14 & 3 & 40 & \bfseries 3 & 1964\\
& RF(16) & 20 & 15 & \safe & 59 & 0.77 & 22883 & 20520 & 17476 & 10777 & 14217 & \bfseries 6965 & \OOM & \OOM & \OOM & \OOM & \TLE\\
\midrule
\multirow{2}{*}{beluga-4}& GB(64) & 5 & 4 & \safe & 1 & 0.00 & 1 & 1 & 1 & 1 & \bfseries 1 & 1 & 1 & 1 & 1 & 1 & 9\\
& RF(64) & 20 & 4 & \safe & 1 & 0.00 & 1 & 1 & 1 & 1 & 1 & 1 & 1 & \bfseries 1 & 1 & 1 & 9\\
\midrule
\multirow{2}{*}{beluga-5}& GB(256) & 5 & 4 & \safe & 1 & 0.00 & 1 & 1 & \bfseries 1 & 1 & \bfseries 1 & 1 & 1 & 1 & 1 & 1 & 9\\
& RF(256) & 30 & 6 & \safe & 1 & 0.00 & 560 & 553 & 632 & 474 & 459 & 372 & 2288 & \bfseries 1 & \OOM & 1 & 27\\
\midrule
\multirow{2}{*}{beluga-6}& GB(64) & 10 & 4 & \safe & 1 & 0.00 & \TLE & \TLE & \TLE & \TLE & \TLE & \TLE & \OOM & 1 & \OOM & \bfseries 1 & 37\\
& RF(64) & 20 & 6 & \safe & 17 & 0.00 & \TLE & \TLE & \TLE & \TLE & \TLE & \TLE & \OOM & 63 & \OOM & \bfseries 7 & 46\\
\midrule
\multirow{4}{*}{\parbox{1.25cm}{transport\\+feat.}}& GB(16) & 5 & 4 & \safe & 17 & 0.01 & 5 & 5 & 5 & 5 & 5 & \bfseries 5 & 5 & 7 & 5 & 8 & 20\\
& RF(16) & 10 & 4 & \safe & 11 & 0.00 & 4 & 4 & 4 & \bfseries 4 & 4 & 4 & 4 & 5 & 4 & 8 & 15\\
& GB(64) & 10 & 4 & \safe & 16 & 0.00 & 16 & 16 & 14 & 15 & 11 & 13 & 20 & 61 & \bfseries 10 & 12 & 20\\
& RF(64) & 5 & 8 & \safe & 17 & 0.01 & 4 & 4 & 4 & \bfseries 4 & 4 & 4 & 4 & 5 & 5 & 7 & 21\\
\end{tabular}
}

\caption{Total runtime in seconds (one run). Boldface: lowest runtime at a precision of 0.01~s. \TLE: time limit (12~h); \OOM: memory limit (4~GB). df/rr: depth-first/round-robin refinement. goal: fraction of goal-reaching simulations \cite{jain24}.}
\label{table}
\end{table*}

\paragraph{Benchmarks.}
We evaluate our system on the benchmark set for additive tree ensemble verification by \citet{jain24}.
Each instance includes a planning task and a reach-avoid property in JANI \cite{JANI} format as well as a tree ensemble in Veritas' \cite{devos21} input format.
The tasks come from the domains \emph{Blocksworld} (\emph{BW-4} to \emph{BW-8}, numbers indicate problem sizes), \emph{beluga},
and a transport domain, coming in versions without (\emph{transport}) and with additional features to help policies (\emph{transport+feature}).
\citeauthor{jain24} trained the policies by imitation learning based on an NN teacher policy. Details about the policies are given in the second column of Table~\ref{table}: the first part gives the training method that was used to train the tree ensemble (\emph{GB} for \emph{Gradient Boosting} or \emph{RF} for \emph{Random Forest}). The following number gives the size of the hidden layers of the teacher NN policy. For Blocksworld, different configurations were trained that either have or do not have explicit access to the information on how many resources are left (CA/CI).

\paragraph{Setup.}
Our implementation is based on the PlaJA codebase~\cite{vea23}. For ADDs and BDDs, we use CUDD \cite{somenzi1998cudd} (vers.\ 3.0.0).
The BDD variable order is static (no dynamic reordering): state variables in model order, with current- and next-state bits interleaved.
All experiments were executed in Apptainer containers based on Ubuntu 22.04 on a single core of Intel Xeon E5-2660 CPUs with a time limit of 12 hours and a memory limit of 4 GB.

\paragraph{Configurations.}
Consider the configurations given in the column header of Table~\ref{table}.
We consider overall three different base methods for computing the policy regions: \emph{ADDs}; \emph{BDDs} (input-region refinement), which keep the boxes of the open node combinations as BDDs and process them first in, first out; and \emph{\vectorRep{}}, which keeps each box as one interval per state variable: it processes the open node combinations last in, first out, tests emptiness on the intervals, and builds their BDDs only when they are resolved.
\vectorRep{} tends to be more efficient than building the BDDs directly.
We experiment with all three label resolvers for \vectorRep{}, and consider the two refinement strategies depth-first (df) and round-robin (rr).
For ADDs and BDDs, we consider two variants: \emph{pre} an offline precomputation of the policy region, before the search; and \emph{inc} an incremental variant.
Our BDD implementation supports only the \emph{all-leaf} resolver and always refines the first tree that has not reached a leaf yet (as in the depth-first strategy).
\vectorRep{} is not compatible with the incremental computation, as testing whether a box intersects the search frontier requires its BDD; all its configurations do an offline precomputation of the regions.

We evaluate our system against the state-of-the-art method \emph{Policy Predicate Abstraction} (PPA)~\cite{jain24} without applicability filtering \cite{Vinzent24AppFilter} using Veritas \cite{devos21} for the transition test (their best configuration).

\paragraph{Results.}

Table~\ref{table} gives the runtime in seconds for the solved instances.
The first two columns give the planning task and the policy as described above. The next two columns describe the number of trees (\emph{\#T}) and their depth (\emph{d}).
The fifth column indicates whether a policy is safe. Most instances in this benchmark set are safe. Only the policy \emph{transport}~\emph{GB(16)} is unsafe.
For \emph{BW-8}~\emph{RF(64)-CA}, \emph{BW-8}~\emph{RF(64)-CI}, and \emph{transport}~\emph{RF(16)} safety was unknown, but we are the first to show that they are safe.
For \emph{BW-8}~\emph{GB(64)-CA}, safety was unknown, and our system could not solve it with 4~GB memory, but we showed safety with a 16~GB memory limit (see footnote; of course we did not include runtime in the table).
\emph{steps} gives the iterations until termination in the symbolic search. A $1$ indicates that in every initial state the policy selects a label without transitions, or that the unsafe region is reached in one step. \emph{goal} gives the fraction of goal-reaching simulation runs reported by \citet{jain24} (10,000 runs from random start states, without applicability filtering). In every initial state, the beluga policies with $1$ step select a label without transitions, and they never reach a goal, so their safety is trivial. Several other safe policies never reach a goal either.

The remaining columns report runtime results. First consider the first six configurations (from the left), which all precompute the policy regions, but using different label resolvers and refinement strategies. Regarding the refinement strategy, the configurations using round-robin (rr in the table) perform marginally better. Regarding the label resolvers, \emph{all-leaf} performs worst, \emph{pairwise} performs best, but the differences are in most instances small. An interesting exception is \emph{transport} with the \emph{RF(16)} policy, in which we see differences between label resolvers as well as refinement strategy.
Scatter plots are included in the \extname{}.

\begin{figure}[t]
\centering
\includegraphics{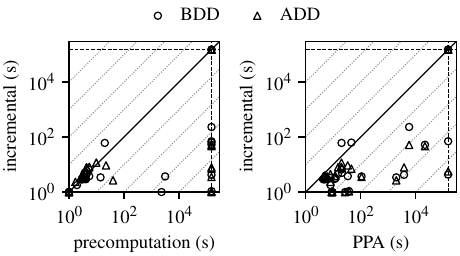}
\caption{Total runtime of precomputed vs.\ incremental policy-region computation (left) and of the incremental configurations vs.\ PPA (right). Unsolved instances are drawn at the dashed lines; dotted: every factor of 10.}
\label{fig:incremental}
\end{figure}

\begin{figure}[t]
\centering
\includegraphics{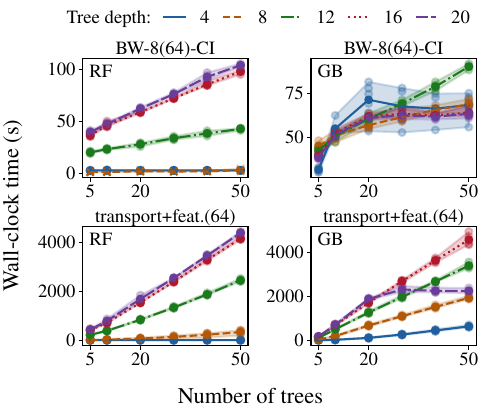}
\caption{Scaling behavior of the \emph{BDD inc} configuration.}
\label{scaling}
\end{figure}

Our two incremental configurations are analyzed next. As given above, we cannot use our \emph{\vectorRep{}} representation for the incremental BDD-based method. Instead, we need to directly represent the regions as BDDs, which is less efficient. This can be seen when comparing the \emph{BDD pre} configuration with the configurations discussed above. However, the different representation increases performance when using the incremental computation (\emph{BDD inc}). The next two columns give the results for the precomputed and incremental ADD-based algorithms. Figure~\ref{fig:incremental} (left) compares precomputation and incremental computation for the BDD-based and the ADD-based method. Incremental computation pays off in most cases in terms of runtime; and it solves more instances. Without the policy regions, symbolic search takes at most 23~s on every solved instance; the remaining time is spent on the policy regions, for which the precomputed variants build up to 47 million live BDD nodes (\emph{BDD pre}), whereas \emph{BDD inc} stays below 10 million (see the \extname{}).

Coming back to all systems (Tab.~\ref{table}), we can see that there is only a single instance (\emph{transport~RF(16)}) not solved by the incremental approaches that is solved by another approach. Here, the \emph{BDD inc} slightly exceeds the memory limit.
Overall, the incremental configurations solve most instances. A direct comparison of them with related work is given in Fig.~\ref{fig:incremental} (right). There are only two instances for which our incremental BDD-based configuration needs more time than PPA, and there is no such instance for the ADD-based configuration.

Based on the \emph{BDD inc} configuration, we want to investigate the scaling behavior of our approach when the sizes of the ensembles and trees grow. Therefore, we trained new policies using the same framework as \citet{jain24}, but with different hyperparameters (see the \extname{}), resulting in ensembles/trees of increasing size.
Figure~\ref{scaling} shows the verification time for two selected instances of the benchmark set (see the \extname{} for the other instances). The verification time is given on the y-axis, the number of trees is given on the x-axis. Different tree depths are given in different colors and line styles.
Each value is based on the verification of five different policies (using the same hyperparameters). The figure gives the area between minimum and maximum verification time, the dots indicate the mean value. There is a single instance in the top left plot using crosses ($\times$) instead of dots (depth 8), indicating that the respective policy is \emph{unsafe}. Across all newly trained policies (see the \extname{}), \emph{BDD inc} finds 44 unsafe ones; their shortest unsafe paths have length 1 (\emph{transport}) or 2 (Blocksworld), except for a gradient-boosting ensemble on \emph{BW-8}~\emph{GB(64)-CA} with 5 trees of depth 12, whose shortest unsafe path has length 15 and is found in 524~s using 1173~MB.
We can see that for the Random Forest policies the verification time increases when the number of trees increases. However, tree depth seems to have a higher impact on verification time. Interestingly, the XGBoost policies show higher variation in runtime, and runtime does not increase in the same regular way.

\footnotetext[2]{Determined by BDD inc in 4.67~h using 15~GB of memory.}
\section{Related Work}

\paragraph{Policy safety verification.}
Besides verification of neural networks and neural controllers \cite{TranYLMNXBJ20,BacciP22,RossiBCP24} and of single decision-tree policies in continuous time \cite{0001LDL23}, the closest work is policy predicate abstraction (PPA) \cite{vea22,vea23,Vinzent24AppFilter}, which \citet{jain24} extend to tree ensembles.
PPA over-approximates the policy-restricted state space by an abstract state space over predicates, refined by CEGAR \cite{vea23}.
Its core step decides, for each candidate abstract transition with label $a$, whether the policy selects $a$ in some concrete state realizing it; for tree ensembles, this is answered by Veritas queries \cite{jain24}.
We instead represent the policy-reachable states exactly as BDDs, so no abstraction needs refining, and evaluate the policy symbolically on whole sets of states via the policy regions.
Symbolic planners for nondeterministic domains already represent policies as BDDs over state-action pairs \cite{CimattiPRT03}; we obtain such a representation from a learned ensemble.

\paragraph{Verification of tree ensembles.}
Most work on tree ensembles checks a single input-output property, typically robustness, by MILP \cite{Kantchelian16}, SMT \cite{Einziger19}, or abstract interpretation \cite{RanzatoZ20}.
VoTE \cite{TornblomN20} checks arbitrary input-output properties by partitioning the input space into boxes on which the ensemble's output is constant, one per leaf combination with a non-empty box, i.e., per \emph{output configuration} of \citet{devos21}.
Our refinement with the all-leaf resolver enumerates the same boxes; the other resolvers stop refining as soon as all leaf combinations below a node combination select the same label, so one region may cover many output configurations.
Aggregating the regions into policy-region BDDs over the state variables is what enables the multi-step reachability analysis of the policy-restricted state space.

Veritas \cite{devos21} shares our notions of boxes and leaf combinations but answers an existential question: it searches for an input satisfying given constraints, e.g., a box, that maximizes the ensemble's output, best-first with anytime bounds, expanding one tree at a time into all its leaves that overlap the current box.
We instead partition the whole state space by the selected label, splitting a single node at a time and closing a region as soon as its label is resolved, whereas a Veritas solution state requires all trees to be resolved.
Moreover, our refinement is restricted to the states the search reaches.
For multiclass ensembles, \citet{DevosCD24} show that reducing a targeted evasion query to one-versus-other queries can be inconclusive: each pairwise query may have a witness, yet the witnesses are different inputs.
Our resolvers ask a universal question, whether $a$ beats every other label on all states of a region, which decomposes into pairwise comparisons, as in their universal formulation of multiclass robustness.
Their multiclass heuristic, which bounds the target class's score from above and the strongest other class's score from below by per-tree extremes, is the optimistic counterpart of our interval resolver.

\paragraph{Decision diagrams for tree ensembles.}
\citet{GossenS21} aggregate random forests into ADDs that branch on the split conditions, and Forest GUMP \cite{MurtoviBNSS23} uses these diagrams to verify input-output properties of random forests.
Our diagrams instead branch on the bits of the state variables, the same as the BDDs of symbolic search, so the policy regions can be intersected with, and restricted to, the reached states.
\section{Conclusion}

Verifying safety properties of ML-based action policies is a notoriously hard task. It involves reasoning about wide parts of a search space as well as the policy decisions. Related work based on policy predicate abstraction (PPA) has shown that \emph{tree ensembles} are more amenable to verification, while being equally suited for training policies as NNs.
In this paper, we have introduced approaches for policy verification based on \emph{symbolic search} using binary decision diagrams (BDDs). While there are BDD-based \emph{search} techniques in the literature, the main challenge is to incorporate the policy decisions, which we capture in \emph{policy regions}.
Our empirical evaluation on the common benchmark set shows that an incremental computation of these regions performs well and beats the state-of-the-art PPA approach on discrete planning tasks.
 
\section*{Acknowledgments}
Funded by the Deutsche Forschungsgemeinschaft (DFG, German Research Foundation) -- project number 572954863 -- Emmy Noether Independent Research Group \emph{Neuro-Symbolic Methods in Sequential Decision Making}.

M. Steinmetz is supported by the Agence Nationale de la Recherche (ANR) under the project TrustD3M \url{https://doi.org/10.67599/ANR-26-CE23-1771}.

\bibliography{aaai2027}

\appendix
\setcounter{secnumdepth}{1}
\section{Policy Region Computation via ADDs: Implementation}
CUDD \cite{somenzi1998cudd}, the decision diagram library we use in our implementation of the ADD-based approach, only supports doubles as terminal values natively.
We work around this limitation by simulating the desired algebraic structure with positive integers (cast to double) as the terminal values.
0 and 1 correspond to Boolean 0 and 1, the next $|\labs|$ numbers $2, \dots, |\labs|+1$ are reserved for the labels.
The integers starting at $|\labs|+2$ are used as ids for the vectors.
A mapping from ids to vectors is maintained in a registry.
Whenever we encounter an unseen vector, we create a new ADD terminal.
The binary addition operator looks up the vectors behind the two operand ids and returns the id of the sum, registering it if it is new.
Our current implementation does not unregister vectors that are no longer needed after intermediate computations, resulting in avoidable memory overhead.
The remaining operators are implemented in the obvious way.

\section{Label Resolvers}

\begin{proposition}\label{prop:sound}
  $\classify^{\allleafs}$, $\classify^{\intervalbounds}$, and $\classify^{\pairwise}$ are sound.
\end{proposition}
\begin{proof}
  Let $\classify(\nodes) = a$ for a node combination $\nodes$, and let $s \in \bbox(\nodes)$.
  Then $s$ lies in the box of a leaf combination $\bm{l} \in \leaves(\nodes)$, and $\ensemble(s) = \nu_{\bm{l}}$.
  In case (2) of Definition~\ref{def:resolvers}, $\bm{l} = \nodes$ and $\policy(s) = \argmax_{a'' \in \labs} \nu_{\nodes}[a''] = a$.
  In case (1), $a$ has a strictly higher score than every $a' \neq a$ in $\nu_{\bm{l}}$, so it is the unique maximum and $\policy(s) = a$, independently of the tie-breaking rule.
  For the pairwise condition,
  $\nu_{\bm{l}}[a] - \nu_{\bm{l}}[a'] \ge \min_{\bm{l}' \in \leaves(\nodes)}(\nu_{\bm{l}'}[a] - \nu_{\bm{l}'}[a']) > 0$;
  for the interval condition,
  $\nu_{\bm{l}}[a] \ge \min_{\bm{l}' \in \leaves(\nodes)} \nu_{\bm{l}'}[a] > \max_{\bm{l}' \in \leaves(\nodes)} \nu_{\bm{l}'}[a'] \ge \nu_{\bm{l}}[a']$.
\end{proof}

\paragraph{Computing the bounds per tree.}
$\leaves(\nodes)$ is the product of the sets $\leaves(N_i)$, and $\nu_{\bm{l}} = \sum_{i=1}^{n} \nu_{l_i}$, so in $\nu_{\bm{l}}[a]$ and $\nu_{\bm{l}}[a] - \nu_{\bm{l}}[a']$ the $i$-th summand depends only on $l_i$.
Hence the minimum and maximum over $\leaves(\nodes)$ are the sums of the per-tree minima and maxima over $\leaves(N_i)$.
Since $\leaves(N) = \leaves(N_<) \uplus \leaves(N_\ge)$ for an internal node $N$, the per-node extremes are the minimum and maximum of those of its children, which gives the bottom-up precomputation.

\section{Hyperparameters for Newly Trained Policies}

For the analysis of the scaling behavior, we trained the policies with the framework of \citet{jain24} using the following hyperparameters:
\begin{itemize}
 \item tree depth: $[4,8,12,16,20]$
 \item number of trees: $[5,10,20,30,40,50]$
 \item for XGBoost we need a learning rate, which we set to $0.8$
\end{itemize}

\section{Additional Empirical Data}

\begin{figure}[!ht]
\centering
\includegraphics{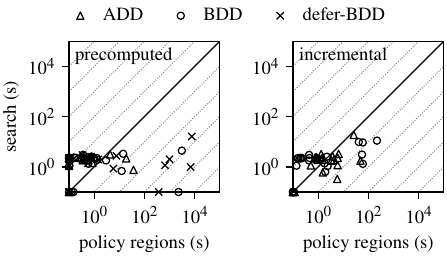}
\caption{Time computing policy regions vs.\ the remaining time of symbolic search, for the solved instances of Table~\ref{table}; values below 0.1~s are drawn at 0.1~s. Points below the diagonal spend more time on the policy regions than on the search; the points on the lower border include the beluga instances on which the search terminates after one step.}
\label{fig:policy-vs-search}
\end{figure}

\begin{table*}[!ht]
\centering
\small
\setlength{\tabcolsep}{4pt}
\begin{tabular}{llrrrrrrrrrrr}
\toprule
 &  & \multicolumn{2}{c}{defer-BDD} & \multicolumn{2}{c}{BDD pre} & \multicolumn{2}{c}{BDD inc} & \multicolumn{2}{c}{ADD pre} & \multicolumn{2}{c}{ADD inc} & PPA\\
\cmidrule(lr){3-4} \cmidrule(lr){5-6} \cmidrule(lr){7-8} \cmidrule(lr){9-10} \cmidrule(lr){11-12} \cmidrule(lr){13-13}
task & policy & MB & nodes & MB & nodes & MB & nodes & MB & nodes & MB & nodes & MB\\
\midrule
BW-4 & GB(32)-CA & 51 & 0.2 & 51 & 0.2 & 52 & 0.2 & 52 & 0.2 & 51 & 0.2 & 430\\
 & RF(32)-CA & 53 & 0.3 & 82 & 0.3 & 52 & 0.3 & 93 & 0.3 & 87 & 0.3 & 430\\
 & GB(64)-CA & 52 & 0.3 & 87 & 0.3 & 52 & 0.3 & 55 & 0.3 & 87 & 0.3 & 430\\
 & RF(64)-CA & 52 & 0.3 & 79 & 0.3 & 53 & 0.3 & 87 & 0.3 & 88 & 0.3 & 431\\
 & GB(16)-CI & 87 & 0.3 & 87 & 0.3 & 54 & 0.3 & 88 & 0.3 & 87 & 0.3 & 430\\
 & RF(16)-CI & 54 & 0.3 & 54 & 0.3 & 54 & 0.3 & 54 & 0.3 & 87 & 0.3 & 430\\
 & GB(32)-CI & 88 & 0.3 & 80 & 0.3 & 53 & 0.3 & 101 & 0.3 & 87 & 0.3 & 429\\
 & RF(32)-CI & 52 & 0.3 & 53 & 0.3 & 53 & 0.3 & 53 & 0.3 & 87 & 0.3 & 429\\
 & GB(64)-CI & 87 & 0.3 & 80 & 0.3 & 52 & 0.3 & 96 & 0.3 & 86 & 0.3 & 431\\
 & RF(64)-CI & 53 & 0.3 & 53 & 0.3 & 52 & 0.3 & 86 & 0.3 & 87 & 0.3 & 430\\
BW-6 & GB(64)-CA & --- &  & // &  & 484 & 9.6 & // &  & 451 & 1.0 & 691\\
 & RF(64)-CA & 255 & 0.9 & // &  & 53 & 0.3 & // &  & 201 & 1.7 & 595\\
 & GB(64)-CI & 320 & 4.5 & 3267 & 46.7 & 94 & 0.4 & // &  & 92 & 0.4 & 441\\
 & RF(64)-CI & 161 & 0.5 & 158 & 0.5 & 92 & 0.4 & 297 & 6.2 & 237 & 3.0 & 439\\
BW-8 & GB(64)-CA & --- &  & // &  & // &  & // &  & // &  & //\\
 & RF(64)-CA & 117 & 1.1 & 117 & 1.1 & 149 & 1.1 & 117 & 1.1 & 219 & 1.1 & //\\
 & GB(64)-CI & --- &  & // &  & 290 & 3.1 & // &  & 359 & 6.9 & 1326\\
 & RF(64)-CI & 1562 & 30.8 & // &  & 344 & 3.4 & // &  & // &  & ---\\
transport & GB(16) & 152 & 0.5 & 264 & 1.6 & 90 & 0.6 & 565 & 12.6 & 95 & 0.5 & 668\\
 & RF(16) & 307 & 1.2 & // &  & // &  & // &  & // &  & ---\\
transport+feat. & GB(16) & 161 & 1.2 & 161 & 1.2 & 151 & 1.2 & 161 & 1.2 & 192 & 1.7 & 442\\
 & RF(16) & 123 & 1.0 & 123 & 1.0 & 139 & 1.0 & 123 & 1.0 & 168 & 1.6 & 442\\
 & GB(64) & 159 & 1.3 & 283 & 1.9 & 198 & 1.4 & 256 & 1.4 & 200 & 1.6 & 442\\
 & RF(64) & 93 & 0.9 & 94 & 0.9 & 110 & 0.9 & 121 & 0.9 & 157 & 1.6 & 443\\
beluga-4 & GB(64) & 28 & 0.0 & 31 & 0.1 & 27 & 0.0 & 31 & 0.1 & 27 & 0.0 & 430\\
 & RF(64) & 28 & 0.0 & 28 & 0.1 & 28 & 0.0 & 31 & 0.0 & 28 & 0.0 & 431\\
beluga-5 & GB(256) & 31 & 0.1 & 31 & 0.1 & 31 & 0.1 & 31 & 0.1 & 31 & 0.1 & 432\\
 & RF(256) & 256 & 0.7 & 1735 & 30.6 & 32 & 0.1 & // &  & 34 & 0.2 & 442\\
beluga-6 & GB(64) & --- &  & // &  & 37 & 0.1 & // &  & 36 & 0.1 & 433\\
 & RF(64) & --- &  & // &  & 338 & 6.4 & // &  & 232 & 1.7 & 434\\
\bottomrule
\end{tabular}
 \caption{Peak memory (MB, resident set size) and peak number of live BDD/ADD nodes (millions, as reported by CUDD) on the instances of Table~\ref{table}, for the solved runs; ---: time limit, //: memory limit (4~GB). \emph{defer-BDD} uses the pairwise resolver with round-robin refinement. PPA's peak memory includes a constant overhead of about 430~MB, which it already reaches on the BW-4 instances that it solves within seconds.}
\label{tab:memory}
\end{table*}

\begin{figure*}[!ht]
\centering
\includegraphics{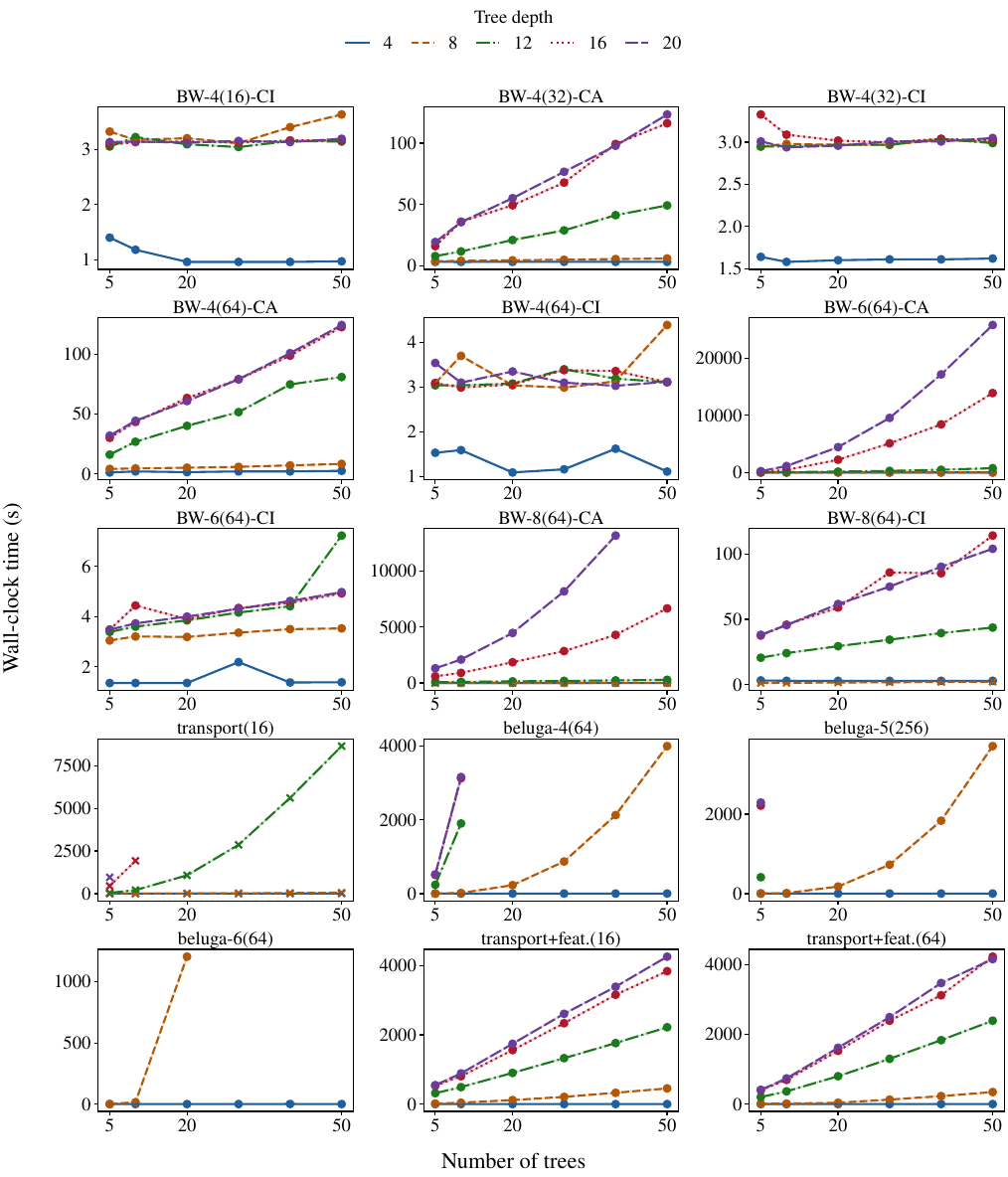}
\caption{Scaling behavior of the \emph{BDD inc} configuration on all instances, random forest policies.}
\end{figure*}

\begin{figure*}[!ht]
\centering
\includegraphics{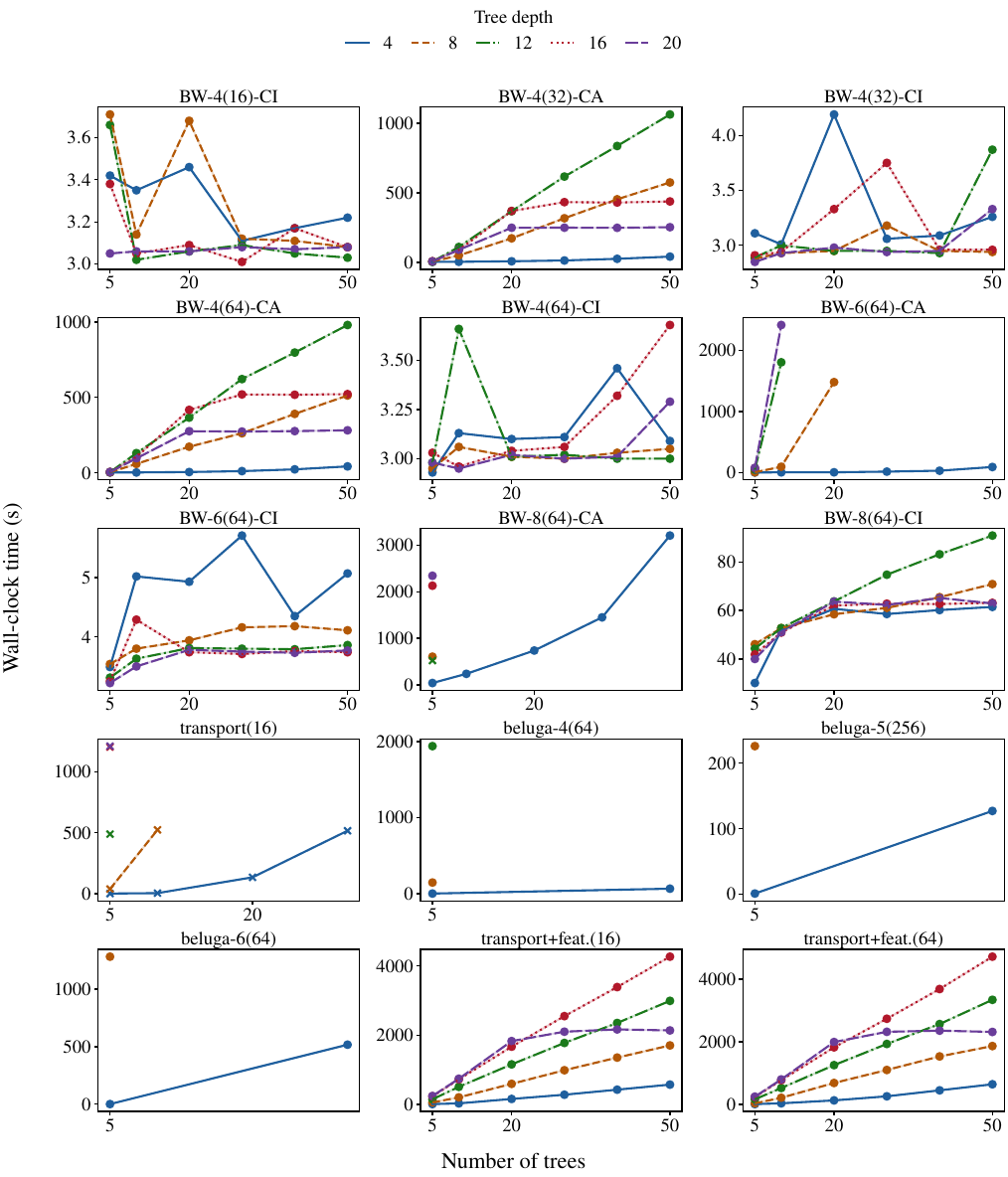}
\caption{Scaling behavior of the \emph{BDD inc} configuration on all instances, gradient boosting (XGBoost) policies.}
\end{figure*}

\begin{figure*}[!ht]
\centering
\includegraphics{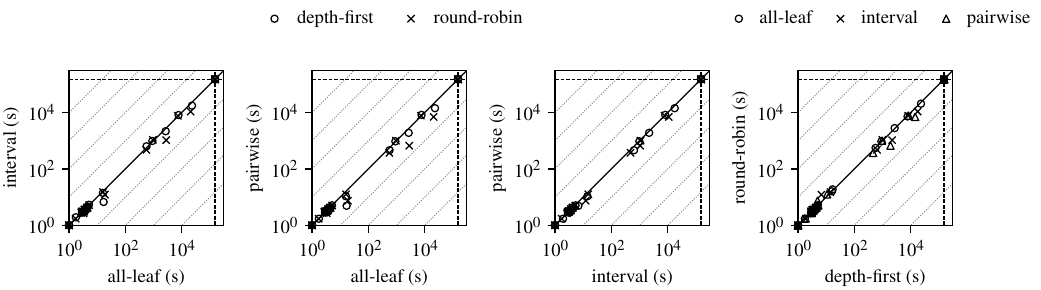}
\caption{Total runtime of the \emph{defer-BDD} configurations. Left three: different label resolvers, for both refinement strategies. Right: the refinement strategies depth-first and round-robin, for each label resolver. Unsolved instances are drawn at the dashed lines; dotted: every factor of 10.}
\end{figure*}

\end{document}